\documentclass[11pt]{article}

\usepackage[margin=1in]{geometry}
\usepackage[authoryear,round]{natbib}
\usepackage{authblk}
\usepackage{times}
\usepackage{latexsym}
\usepackage[T1]{fontenc}
\usepackage[utf8]{inputenc}
\usepackage{microtype}
\usepackage{inconsolata}
\usepackage{graphicx}
\usepackage{booktabs}
\usepackage{multirow}
\usepackage{float}
\usepackage{amsmath,amssymb,amsthm}
\usepackage{xcolor}
\usepackage{enumitem}
\usepackage{url}
\newtheorem{proposition}{Proposition}
\newtheorem{lemma}{Lemma}
\newcommand{\cD}{\mathcal{D}}
\newcommand{\cP}{\mathcal{P}}
\newcommand{\cF}{\mathcal{F}}

\newcommand{\risk}{R}
\newcommand{\cov}{C}
\newcommand{\cost}{J}
\newcommand{\UR}{U_{R}}
\newcommand{\LC}{L_{C}}

\title{One Audit, Many Service Targets:\\Preventing Unsupported Commitments in LLM Routing}

\author[1]{Minxuan Hu}
\author[2]{Qishi Zhan\thanks{Corresponding author.}}
\affil[1]{Cornell University, USA}
\affil[2]{Marquette University, USA}
\date{}

\begin{document}
\maketitle

\begin{abstract}
A routing policy may be chosen using a finite audit---but can its operator also use that audit to decide what service level to promise? We study the joint selection of LLM routing behavior and numerical accepted-error--coverage commitments. Across three benchmark resources, 25 serving populations, and two router families, a $2\times2$ comparison finds positive policy--target interactions: adapting the promise lowers aggregate held-out threshold crossings when the policy is audit-independent but raises them after audit-based policy selection. Finer numerical choices reduce empirical feasibility headroom, although the increase in observed violations is less uniform. The statistical tension is that these additional promises introduce no new risk or coverage quantities for a frozen policy. We construct a reusable support map using simultaneous exact bounds, allowing even continuous numerical target choice after an audit without additional target-count confidence allocation. At twelve targets, empirical joint-selection threshold crossings range from 39.5--48.9\% across six benchmark--router settings, versus 0--1.7\% under certification. Certified deployment is approximately 79\% on LLMRouterBench and 100\% on SPROUT and xRouteBench; certification may require weaker promises, policy changes, or deferral.
\end{abstract}

\section{Introduction}

An LLM router decides which language model answers a request and whether to abstain. Deployment entails another decision: what accepted-error and coverage levels can the operator credibly promise? The policy determines routing behavior; its numerical service target specifies the maximum error rate among accepted requests and the minimum fraction of requests served. The promise is a claim about the policy, not a change to its predictions.

Cost-aware routing exploits differences in model quality and expenditure \citep{chen2023frugalgpt,ding2024hybrid,ong2024routellm,dekoninck2025unified}, while service-aware routing typically optimizes against given requirements \citep{feng2025ipr,woisetschlager2025mess,bhatti2026proteus}. For example, an operator may use an audit to select an attractive router based on estimated cost, error, and coverage, then use those same estimates to set its advertised error ceiling and coverage floor. The resulting policy--promise pair may look empirically feasible without adequate statistical support. The two adaptive decisions should therefore be studied together.

Across LLMRouterBench, SPROUT, and xRouteBench, our $2\times2$ comparisons find the same conditional reversal for KNN and cluster routing: numerical target adaptation lowers aggregate held-out threshold crossings for audit-independent policies but raises them after audit-based policy selection. This dependence on how the policy was selected makes the numerical promise an additional deployment decision rather than a passive performance label.

Finer numerical choices also let ambition-seeking selection approach a noisy feasibility boundary. Across all six settings, refinement from twelve targets to a continuous path reduces empirical headroom, although held-out violations increase less uniformly. Yet for a frozen policy every target queries the same accepted-error and coverage quantities: numerical flexibility expands empirical search without expanding the policy-level quantities to certify. This distinction motivates the statistical resolution.

\begin{figure*}[t]
  \centering
  \includegraphics[width=\textwidth]{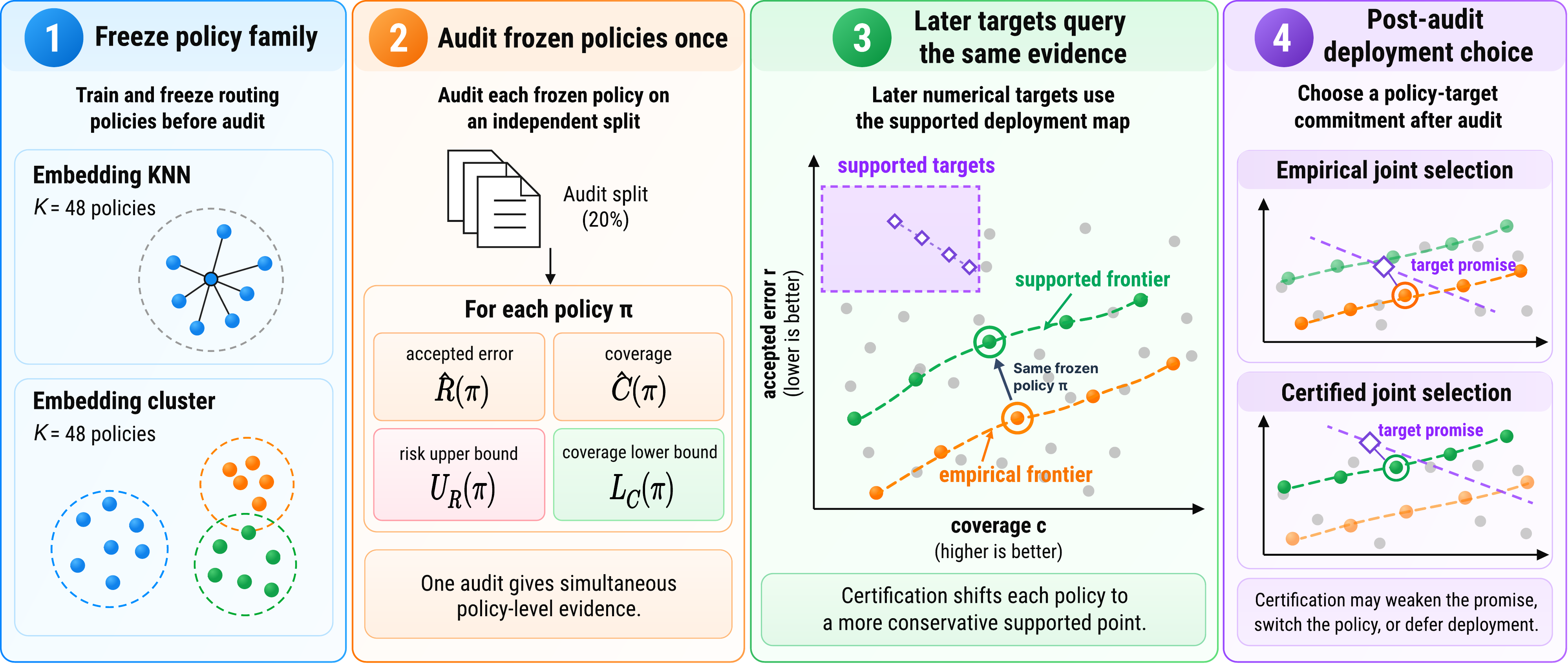}
  \caption{Policy selection and numerical service-target commitment. A frozen policy family is audited once. Point-estimate optimization may favor promises near an uncertain feasibility boundary, whereas simultaneous policy-level evidence identifies which numerical commitments remain supported.}
  \label{fig:overview}
\end{figure*}

We turn this distinction into a reusable deployment map. For every policy $\pi$ frozen independently of the certification audit, an exact upper bound $U_R(\pi)$ on accepted error and lower bound $L_C(\pi)$ on coverage define
\begin{equation}
\mathcal D_\alpha=\{(\pi,r,c):U_R(\pi)\le r,\ L_C(\pi)\ge c\}.
\end{equation}
One simultaneous audit event supports every commitment in the map. A deployment rule can therefore choose numerical promises afterward, including from a continuous path, without allocating additional confidence across those targets. Figure~\ref{fig:overview} illustrates how a frozen policy family, audit evidence, and later numerical promises fit together.

\noindent\textbf{Contributions.} We make three contributions:
\begin{enumerate}[leftmargin=*,itemsep=2pt,topsep=3pt]
\item \textbf{Policy--target adaptation.} A factorial study across three benchmark resources and two routers finds positive interactions of +25.0 to +40.8 percentage points.
\item \textbf{Numerical boundary pressure.} Target refinement consistently erodes empirical feasibility headroom, with heterogeneous changes in held-out violations.
\item \textbf{Reusable audit support.} Simultaneous bounds permit later numerical promises without target-count confidence correction; we quantify reliability, ambition, and deployment tradeoffs.
\end{enumerate}

\section{Related Work}

\paragraph{Routing and selectable service targets.}
Routing and cascades exploit model quality--cost heterogeneity \citep{chen2023frugalgpt,ding2024hybrid,automix2024,dohan2022language,dekoninck2025unified}. Preference, contrastive, IRT-based, and budget-aware variants offer alternative policy families \citep{ong2024routellm,chen2024routerdc,somerstep2025carrot,song2025irtrouter,panda2025pilot,shen2025sater,wang2025mixllm,shah2025selectroute}; benchmark resources include RouterBench, RouterEval, LLMRouterBench, and xRouteBench \citep{shnitzer2023large,hu2024routerbench,huang2025routereval,li2026llmrouterbench,feng2026llmrouter}. Closest operationally, MESS+ addresses SLA compliance, PROTEUS handles runtime accuracy targets, and related systems expose quality--cost or expenditure constraints \citep{woisetschlager2025mess,bhatti2026proteus,valkanas2025c3po,feng2025ipr}. We ask a different question: when an operator selects the advertised numerical promise from an audit, what evidence supports it for the chosen frozen policy?

\paragraph{Risk control and post-audit selection.}
Selective prediction studies risk--coverage tradeoffs with abstention \citep{chow1970optimum,elyaniv2010foundations,geifman2017selective,geifman2019selectivenet}. Risk calibration, Learn Then Test, and Pareto Testing provide finite-sample tools \citep{bates2021risk,angelopoulos2021learntest,angelopoulos2022conformal,laufergoldshtein2023pareto}. \citet{yu2026joint} certify adaptive finite-grid choices of selective risk, acceptance, and utility; \citet{liu2026certify} study cross-model risk--coverage maps under covariate shift; and \citet{zhu2026posthoc} study post-hoc operating-point selection, including general-risk extensions. In LLM routing, RACER calibrates set-valued model decisions with abstention \citep{hao2026racer}; conformal routing also addresses risk requirements \citep{uddin2026conformal}. Our focus is the empirical interaction between audit-based routing-policy selection and numerical service-promise selection, and the commitments supported by reusable policy-level evidence. This problem also relates to adaptive model-selection bias \citep{leeb2005model,cawley2010overfitting,berk2013valid,efron2014estimation,taylor2015statistical,dwork2015preserving}.

\section{Post-Audit Policy and Service-Target Commitment}
\label{sec:problem}

\subsection{Policies and numerical commitments}

Let $X\sim P$ denote a deployment request. A policy $\pi\in\cP$ selects a language model or abstains. Write $A_{\pi}(X)\in\{0,1\}$ for acceptance, and $L_{\pi}(X)\in\{0,1\}$ for an incorrect response when accepted. The relevant policy quantities are
\begin{align}
\cov(\pi)&=\Pr(A_{\pi}(X)=1),\\
\risk(\pi)&=\Pr(L_{\pi}(X)=1\mid A_{\pi}(X)=1),\\
\cost(\pi)&=\mathbb{E}[j_{\pi}(X)],
\end{align}
where $j_{\pi}(X)$ is candidate-call expenditure. Risk is defined when coverage is positive; we set it to zero by convention at zero coverage. A numerical service target $t=(r,c)$ promises accepted error at most $r$ and coverage at least $c$. The policy meets that target when
\begin{equation}
\risk(\pi)\le r,\qquad \cov(\pi)\ge c.
\end{equation}
Thus a policy specifies routing behavior, whereas a commitment pairs the policy with a claim about that behavior. A commitment is \emph{audit-supported} at level $1-\alpha$ when it belongs to the simultaneous map in Section~\ref{sec:map}. Unsupported means not certified by the available audit, not known population infeasibility.

\subsection{Two adaptive decisions and empirical headroom}

Changing a model-choice rule or abstention threshold changes the policy and potentially its risk, coverage, and cost. Choosing a different numerical target for a fixed policy changes none of those quantities; it changes only which claims are being considered. In our experiments, ``fixed'' means chosen independently of the certification audit, whereas ``adaptive'' means chosen using it (Section~\ref{sec:protocol}).

For an empirically feasible policy--target pair, define the risk and coverage slack
\begin{equation}
h_R(\pi,t)=r-\widehat R(\pi),\qquad
h_C(\pi,t)=\widehat C(\pi)-c,
\end{equation}
and the minimum \emph{empirical headroom}
\begin{equation}
h(\pi,t)=\min\{h_R(\pi,t),h_C(\pi,t)\}.
\label{eq:headroom}
\end{equation}
Along a continuous path toward stricter promises, the most ambitious empirically feasible target reaches a point-estimate boundary unless the strictest endpoint is feasible. A finer grid can move the chosen promise closer to that boundary. Appendix~\ref{app:proof} gives the formal statement and proof; Section~\ref{sec:dense} measures how numerical resolution changes empirical headroom and held-out reliability.

\section{One Audit Supports Many Later Numerical Targets}
\label{sec:map}

We freeze the candidate routing policies independently of the certification audit and use that audit to determine which policy--target commitments have statistical support. The resulting map allows subsequent choice among supported promises, including a different policy or deferral when necessary.

\subsection{One simultaneous audit event}

Assume the finite family $\cP$ of size $K$ is fixed independently of an i.i.d. audit sample of size $n$ from the deployment population. For policy $\pi$, let $M_{\pi}=\sum_i A_{\pi}(X_i)$ count accepted requests and $E_{\pi}=\sum_i A_{\pi}(X_i)L_{\pi}(X_i)$ count accepted errors. One-sided exact Clopper--Pearson bounds \citep{clopper1934use} give $\UR(\pi)$ for accepted error using $(E_{\pi},M_{\pi})$ and $\LC(\pi)$ for coverage using $(M_{\pi},n)$. If $M_{\pi}=0$, we set $\UR(\pi)=1$ and $\LC(\pi)=0$ rather than selecting policies after observing their accepted counts.

Allocate $\delta=\alpha/(2K)$ to each risk and coverage statement. The union bound gives
\begin{equation}
\begin{aligned}
\Pr\!\big(&\risk(\pi)\le\UR(\pi),\ \cov(\pi)\ge\LC(\pi)\\
&\text{for every }\pi\in\cP\big)\ge 1-\alpha.
\end{aligned}
\label{eq:event}
\end{equation}
This event is simultaneous over the policies and their two audited quantities. It is not indexed by the number of numerical service targets to be evaluated later.

\subsection{Supported map and post-audit selection}

A target $(r,c)$ is supported for the policies in
\begin{equation}
\cF_{\mathrm{cert}}(r,c)=\{\pi\in\cP:\UR(\pi)\le r,\ \LC(\pi)\ge c\}.
\end{equation}
Collecting these choices defines the deployment map
\begin{equation}
\cD_{\alpha}=\{(\pi,r,c):\pi\in\cF_{\mathrm{cert}}(r,c)\}.
\end{equation}

\begin{proposition}[Post-audit numerical target commitment]
\label{prop:map}
Suppose Eq.~\ref{eq:event} holds with probability at least $1-\alpha$. Then, on the same event, every $(\pi,r,c)\in\cD_{\alpha}$ satisfies $\risk(\pi)\le r$ and $\cov(\pi)\ge c$. Consequently, any audit-dependent selection rule whose deployed output $(\widehat\pi,\widehat r,\widehat c)$ belongs to $\cD_{\alpha}$ selects a population-feasible commitment with probability at least $1-\alpha$ over the audit.
\end{proposition}

The statement applies to the independently frozen policy family and its audited serving population; exact-bound formulas and proof appear in Appendix~\ref{app:proof}. Because the event is simultaneous over policies, a deployment rule may search a finite, dense, or continuous target menu after auditing without a target-count multiplicity correction.

The confidence margins $m_R(\pi)=\UR(\pi)-\widehat R(\pi)$ and $m_C(\pi)=\widehat C(\pi)-\LC(\pi)$ require headroom $h_R\ge m_R$ and $h_C\ge m_C$: supported commitments need uncertainty-sized buffers beyond empirical feasibility. Crucially, the same map supports two operational decisions. An operator can retrieve frozen policies meeting a requested contract or, when service tiers are selectable, rank supported policy--target pairs by its deployment preferences. Neither changes the simultaneous confidence event. For instance, different service tiers may be considered after auditing without evaluating another batch of routing policies, provided the candidate policies and serving population stay fixed. The resulting map is more informative than a pass/fail decision for one preset threshold: it displays which policies can substantiate which numerical promises, including the option to decline deployment when none is supported. The audit thereby identifies the supported service choices available across the frozen policy family.

\section{Experimental Protocol}
\label{sec:protocol}

\subsection{Serving populations and independent splits}

We evaluate three benchmark resources with different serving populations, quality measures, candidate models, and USD tariff schedules. LLMRouterBench contains nine datasets, 12,042 retained requests, and ten eligible models \citep{li2026llmrouterbench}. SPROUT, released with CARROT \citep{somerstep2025carrot}, contains 43,669 deduplicated requests and twelve primary models in six serving-family populations (GPQA, MATH, MMLU-Pro, MuSR, OpenHermes, and RAGBench); contracts concern each family's observed request mixture, not its constituent tasks. A thirteen-model SPROUT pool is analyzed separately. The xRouteBench panel \citep{feng2026llmrouter} contains ten populations, 6,880 requests, and eighteen candidate models, including one time-series perception population with 560 source-group-separated requests. The three resources are evaluated separately rather than pooling their scoring conventions or tariffs (Appendix~\ref{app:data}).

For every population and each of twenty predetermined seeds, requests (grouped by upstream source for time-series perception) are split into 40\% fitting, 20\% selection, 20\% certification audit, and 20\% untouched test. Fitting trains the routers; selection fixes their thresholds, candidate policy family, and audit-independent factorial references. The independent audit supplies empirical or certified policy--target evidence. Test outcomes assess the final choices. All reported guarantees concern the population represented by that audit under the sampling assumptions.

\subsection{Frozen policies and expenditure}

We use embedding-based KNN and cluster-conditional routers. KNN predicts model quality and raw nonnegative USD expenditure by distance-weighted arithmetic neighbors; the cluster router uses within-cluster arithmetic means. Twelve fixed cost weights crossed with four selection-only acceptance thresholds (nominally 100\%, 80\%, 60\%, and 40\%) yield $K=48$ policies per router, population, and seed. We retain behaviorally identical policies in the confidence allocation. Prediction loss combines quality with cost normalized using the fitting split only (Appendix~\ref{app:routers}).

Expenditure measures recorded candidate calls at each benchmark's pinned model tariffs. For xRouteBench time-series inputs, the reported expenditure covers candidate calls; offline caption generation lies outside this measured cost. Routers fit the source fractional-quality labels, whereas accepted-error certification uses benchmark-defined binary success; for SPROUT, success requires full evaluator credit (Appendix~\ref{app:data}).

\subsection{Numerical promises and four workflows}

The primary menu consists of twelve evenly spaced tiers $z_i=(i-1)/11$, $i=1,\ldots,12$, along
\begin{equation}
\begin{aligned}
r(z)&=.75-.55z,&c(z)&=.30+.55z,\\
b(z)&=.15+.85z,&z&\in[0,1].
\end{aligned}
\label{eq:target-path}
\end{equation}
Here $r$ is the accepted-error ceiling, $c$ the coverage floor, and $b$ a constructed service-ambition index. The endpoints range from 75\% error/30\% coverage to a stricter 20\% error/85\% coverage commitment. This controlled ladder varies the strictness and resolution of service promises under a common selection objective. We evaluate smaller menus, grids of 12--96 choices, a continuous path, and a nonlinear-ladder sensitivity (Appendix~\ref{app:targets}).

Let $\widehat J_A(\pi)$ be audit-estimated candidate-call expenditure and $s$ the fit-split cost scale. Empirical joint choice maximizes
\begin{equation}
\widehat U(\pi,z)=b(z)-.25\,\widehat J_A(\pi)/s
\label{eq:selection-objective}
\end{equation}
subject to point-estimate feasibility; certified choice optimizes the same objective and menu over $\cD_\alpha$ at $\alpha=.10$. Both procedures defer when no admissible pair exists. The ambition score ranks experimental service commitments, so our comparisons isolate how the evidentiary constraint changes that choice.

To distinguish the two adaptive choices, we compare four workflows: fixed policy/fixed target ($FF$), audit-adaptive policy/fixed target ($AF$), fixed policy/audit-adaptive target ($FA$), and both audit-adaptive ($AA$). ``Fixed'' means chosen on data independent of the certification audit. Each workflow makes a complete deployment decision, including whether to defer and which promise to offer.

\subsection{Outcomes and uncertainty}

A held-out contract failure occurs when a deployed policy's test-estimated accepted error exceeds its promised ceiling or test-estimated coverage falls below its coverage floor. This diagnostic measures test-set boundary crossings; the simultaneous support guarantee concerns population quantities. Deferrals count as zero failures in the primary per-decision-opportunity rate, so we report deployment alongside failure. Severity, service ambition, and expenditure are reported with explicit opportunity-level and conditional-on-deployment denominators (Appendix~\ref{app:aggregation}).

For failure indicator $Y$, our primary factorial interaction is
\begin{equation}
\Delta=(Y_{AA}-Y_{AF})-(Y_{FA}-Y_{FF}).
\label{eq:interaction}
\end{equation}
We average twenty seeds within each serving population, then weight populations equally within each benchmark (nine LLMRouterBench datasets, six SPROUT families, or ten xRouteBench populations). Descriptive 95\% Student-$t$ intervals use these population means; seeds are not independent population replicates.

\section{Results}
\label{sec:results}

Across three resources and two router families, we examine policy--target interactions, numerical boundary pressure, and the reliability--ambition--deployment tradeoff under certification.

\subsection{Policy selection changes the effect of target adaptation}
\label{sec:phenomenon}

\begin{figure*}[t]
 \centering
 \includegraphics[width=\textwidth]{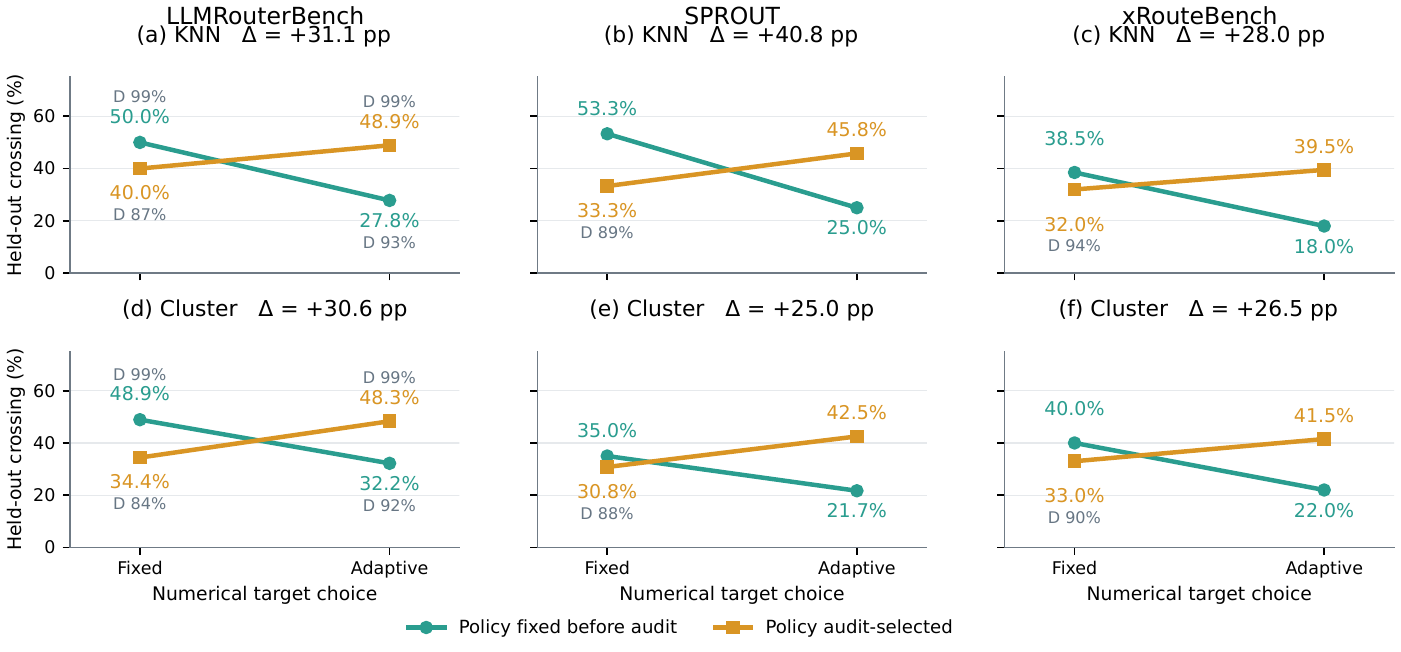}
 \caption{Policy--target interaction at twelve service choices across three benchmark resources (columns) and two routers (rows). Lines compare target adaptation under audit-independent and audit-selected policies. Labels denote held-out threshold crossings per decision opportunity; $D$ indicates deployment when below 100\%. The interaction $\Delta$ is the difference in line slopes (percentage points).}
 \label{fig:factorial}
\end{figure*}

Figure~\ref{fig:factorial} presents all six benchmark--router settings in two rows (KNN and cluster) and three benchmark columns; point labels show held-out crossings, with $D$ denoting deployment where below 100\%. Across these settings, adapting the numerical target with an audit-independent policy lowers aggregate held-out crossings by approximately 13--28 percentage points per decision opportunity. Once the policy is chosen from that same audit, adapting the target instead raises crossings by 7.5--14 points (Figure~\ref{fig:factorial}). The conditional reversal, rather than joint selection's absolute violation rate, is the central empirical finding. For example, the numerical promise is free to adapt to the same frozen policy in the fixed-policy comparison, whereas the adaptive-policy comparison also selects routing behavior from noisy audit estimates. The two freedoms therefore change the deployment workflow in different ways; their combined outcome cannot be inferred by evaluating only policy selection or only promise selection in isolation.

\begin{table*}[t]
\centering\small
\begin{tabular}{llrrr}
\toprule
Benchmark & Router & Failure interaction (pp) & 95\% interval (pp) & Positive populations \\
\midrule
LLMRouterBench & KNN & +31.1 & [18.0, 44.3] & 8/9 \\
LLMRouterBench & Cluster & +30.6 & [19.8, 41.3] & 9/9 \\
SPROUT & KNN & +40.8 & [16.6, 65.1] & 5/6 \\
SPROUT & Cluster & +25.0 & [4.5, 45.5] & 5/6 \\
xRouteBench & KNN & +28.0 & [8.9, 47.1] & 7/10 \\
xRouteBench & Cluster & +26.5 & [13.7, 39.3] & 9/10 \\
\bottomrule
\end{tabular}
\caption{Factorial interactions at $M=12$ in held-out threshold crossings per decision opportunity. Descriptive Student-$t$ intervals use equally weighted serving-population means after averaging twenty seeds, calculated separately within each benchmark resource.}
\label{tab:interaction}
\end{table*}

Interactions range from +25.0 to +40.8 percentage points, and all six descriptive population-level intervals exclude zero (Table~\ref{tab:interaction}). The table also reports population-level consistency; seed averaging precedes population-level inference.

Because workflows can differ in promises and deployment, $\Delta$ compares complete commitment-selection procedures, not an isolated causal effect. Joint choice need not have the highest absolute crossing rate: for LLMRouterBench KNN, the fixed-policy/fixed-target workflow records 50.0\% crossings, compared with 48.9\% for joint adaptation (Figure~\ref{fig:factorial}; Appendix Table~\ref{tab:factorial-cells}). The interaction instead measures how the effect of target choice differs across policy-selection regimes. An exploratory common-deployment diagnostic retains positive but attenuated interactions (Appendix~\ref{app:factorial-details}).

\subsection{Finer numerical targets increase empirical boundary pressure}
\label{sec:dense}

\begin{figure*}[t]
 \centering
 \includegraphics[width=\textwidth]{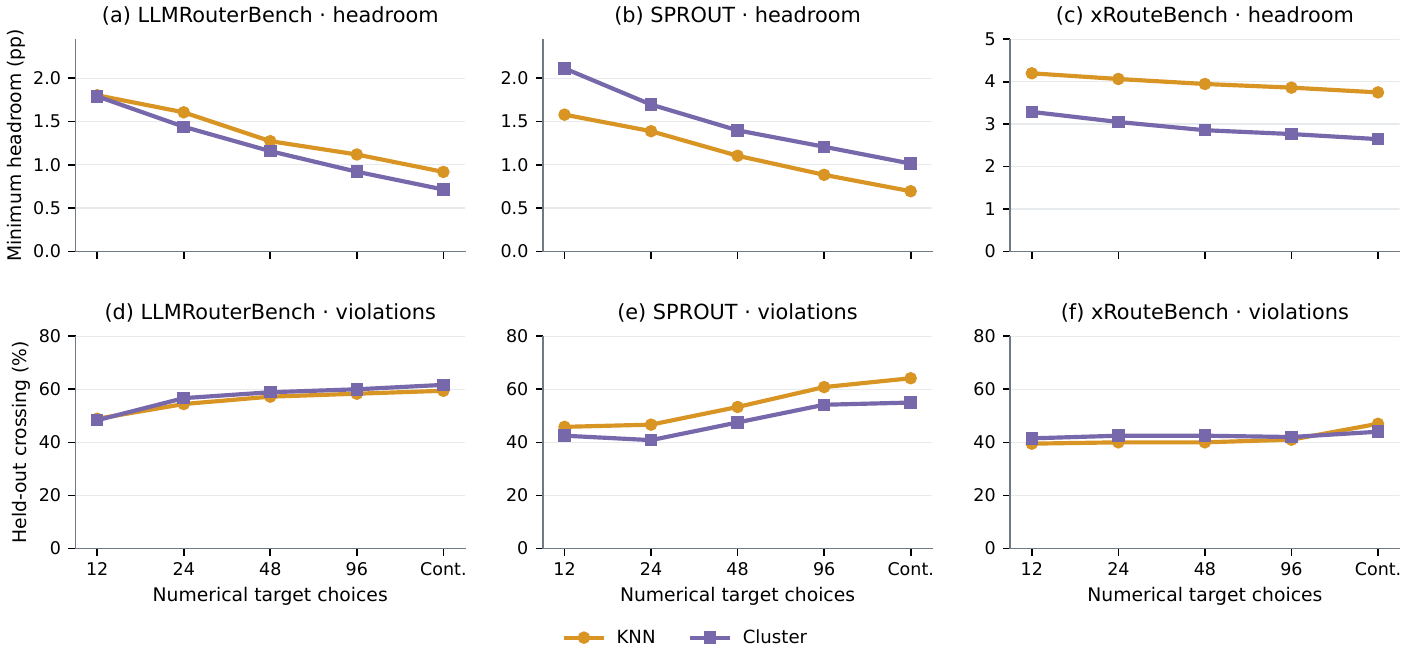}
 \caption{Empirical joint selection as target resolution increases across three benchmark columns. Top: mean minimum point-estimate headroom (percentage points); the headroom axis uses different labeled scales for xRouteBench. Bottom: held-out threshold crossings per decision opportunity (percent) on a common scale. xRouteBench cluster shows only a small, statistically uncertain rise in held-out crossings.}
 \label{fig:resolution}
\end{figure*}

Along the prespecified service-target path, greater ambition requires a lower accepted-error ceiling and a higher coverage floor. For a frozen routing policy, an ambition-seeking selector therefore prefers the strictest promise that appears feasible under the audit estimates. Finer target increments can move that choice progressively closer to the estimated feasibility boundary, without changing the underlying policy estimates. Appendix~\ref{app:proof} formalizes this geometric possibility; Figure~\ref{fig:resolution} examines its empirical counterpart. The chosen policy may also change as the numerical grid is refined, so a smaller margin does not mechanically imply a larger held-out crossing rate.

From twelve choices to continuous selection, mean empirical headroom decreases in all six benchmark--router settings (Figure~\ref{fig:resolution}). For LLMRouterBench KNN it falls from .0180 to .0092 as crossings rise from 48.9\% to 59.4\%; for SPROUT KNN it falls from .0158 to .0070 as crossings rise from 45.8\% to 64.2\%. These endpoint values are tabulated in Appendix Table~\ref{tab:dense-endpoints}. The LLMRouterBench and SPROUT cluster settings also show higher endpoint crossings (Appendix~\ref{app:dense}). On xRouteBench, crossings increase by 7.5 pp for KNN (95\% interval [3.3, 11.7]) but only 2.5 pp for cluster ([-1.7, 6.7]), despite decreased headroom in both (Appendix~\ref{app:xroute}). Thus boundary pressure is a consistent geometric pattern, whereas violation growth is heterogeneous. Numerical refinement permits smaller empirical buffers and can change the selected policy, helping explain why held-out crossing patterns differ across settings. Crucially, numerical refinement creates no additional risk or coverage estimand for a frozen policy.

\subsection{Certified commitments: reliability and service tradeoffs}
\label{sec:closure}

We next restrict joint policy--target choice to the map in Section~\ref{sec:map}, leaving the targets and selection objective unchanged. Table~\ref{tab:closure} reports all three essential outcomes together: held-out failure, deployment, and ambition per decision opportunity.

\begin{table*}[t]
\centering\small
\begin{tabular}{llrrrrrr}
\toprule
 & & \multicolumn{2}{c}{Failure (\%)} & \multicolumn{2}{c}{Deployment (\%)} & \multicolumn{2}{c}{Ambition index / opportunity} \\
Benchmark & Router & Emp. & Cert. & Emp. & Cert. & Emp. & Cert. \\
\midrule
LLMRouterBench & KNN & 48.9 & 0.6 & 98.9 & 79.4 & .731 & .460 \\
LLMRouterBench & Cluster & 48.3 & 0.6 & 98.9 & 78.9 & .718 & .454 \\
SPROUT & KNN & 45.8 & 0.0 & 100.0 & 100.0 & .817 & .704 \\
SPROUT & Cluster & 42.5 & 1.7 & 100.0 & 100.0 & .815 & .699 \\
xRouteBench & KNN & 39.5 & 0.5 & 100.0 & 100.0 & .944 & .817 \\
xRouteBench & Cluster & 41.5 & 0.5 & 100.0 & 100.0 & .934 & .806 \\
\bottomrule
\end{tabular}
\caption{Empirical versus certified joint selection at twelve targets across three benchmark resources. Failure and deployment are measured per decision opportunity, equally weighting populations within each resource; deferral counts as no failure and zero constructed ambition. Conditional-on-deployment metrics appear in Appendix~\ref{app:aggregation}.}
\label{tab:closure}
\end{table*}

At twelve targets, held-out threshold crossings fall from 39.5--48.9\% under empirical joint choice to 0--1.7\% under supported selection across the six settings (Table~\ref{tab:closure}). These are finite-test diagnostics; Proposition~\ref{prop:map} instead guarantees population feasibility of supported commitments with probability at least $1-\alpha$ over the audit.

The operational price differs: certified LLMRouterBench deployment is approximately 79\%, with deferrals concentrated in HLE and SWE-bench (Appendix Table~\ref{tab:llmrouterbench-deploy-dataset}), whereas SPROUT and xRouteBench retain 100\% deployment by choosing supportable, less demanding or different policy--promise pairs. The two outcomes should not be conflated: deferral means the available audit could not justify an admissible commitment, whereas a relaxed service level can allow continued deployment within the supported map. On xRouteBench, the constructed ambition index declines by .126/.128 (KNN/cluster) and benchmark-tariff candidate-call expenditure increases (Appendix Table~\ref{tab:xroute-tradeoff}). The map specifies which policy--promise pairs can be substantiated by the available audit, exposing their differences in availability, ambition, and candidate-call expenditure.

The promise change is substantial even among opportunities that deploy. On the matched LLMRouterBench KNN certified-deployment subset, the average accepted-error ceiling rises from 28.7\% under empirical choice to 47.2\% under certification, while the promised coverage floor falls from 76.3\% to 57.8\%. About half of these deployed opportunities retain the same policy identifier (Appendix Table~\ref{tab:changes}); certification can change the promise even when the routing policy stays fixed. The map thus separates the service level an operator can substantiate from the behavior of the selected router.

The distinction persists when numerical target choice becomes continuous rather than merely denser. Empirical held-out crossings reach 59.4\%/61.7\% for LLMRouterBench (KNN/cluster), 64.2\%/55.0\% for SPROUT, and 47.0\%/44.0\% for xRouteBench. Restriction to the same supported map reduces these rates to 1.7\%/1.7\%, 4.2\%/2.5\%, and 2.0\%/1.5\%, respectively, with certified deployment still approximately 79\% for LLMRouterBench and 100\% for the other two resources. The $\alpha/(2K)$ allocation remains unchanged as the numerical menu becomes continuous (Appendix Table~\ref{tab:continuous-closure} and Appendix~\ref{app:xroute}). This comparison directly connects the vulnerability studied in Figure~\ref{fig:resolution} with the inferential advantage of auditing policies rather than assigning a separate confidence penalty to each numerical promise: continuous choice increases the search space, but it does not increase the set of risk and coverage parameters that the event in Eq.~\ref{eq:event} must cover.

Numerical flexibility also retains modest value within the certified map. From twelve targets to continuous choice, the certified ambition index per decision opportunity increases by .020--.026 across all six benchmark--router settings, with unchanged certified deployment rates (Appendix~\ref{app:dense}, Table~\ref{tab:cert-ambition-refinement}). These descriptive gains quantify finer choice among supported promises under the same confidence allocation.

\subsection{Heterogeneity and architectural robustness}
\label{sec:external}

Interactions vary across serving populations: SPROUT's MATH family has a zero contrast, and no xRouteBench population has a negative one (Table~\ref{tab:interaction}; Appendices~\ref{app:sensitivity} and~\ref{app:xroute}). Nonlinear-ladder and thirteen-model SPROUT sensitivities are reported in Appendix~\ref{app:sensitivity}.

Among the ten xRouteBench populations, the time-series perception workload shows interactions of +65 pp for KNN and +35 pp for cluster using the released raw-values-plus-caption representation. Candidate-call expenditure excludes offline caption generation (Appendix Table~\ref{tab:xroute-pops}).

A separately trained matrix-factorization preference router (TextMF) yields a +32.2 pp interaction ([20.7, 43.8]) on the same nine LLMRouterBench datasets; certification changes crossings from 43.9\% to 0.6\% with 78.3\% deployment (Appendix~\ref{app:textmf}, Table~\ref{tab:textmf-factorial}). These results extend the qualitative interaction and certification pattern to a learned preference-router family.

\section{Discussion and Conclusion}

Selecting an LLM router and choosing what it promises are distinct deployment decisions. Across three benchmark resources, numerical target adaptation exhibits an adverse interaction with audit-based policy selection; finer target choice erodes empirical feasibility margins even when held-out crossings do not rise uniformly. The practical difficulty is not simply selecting an accurate router, but deciding which numerical risk and coverage claims can be made about that router after both decisions have been informed by finite data. These findings expose the vulnerability of selecting service commitments from point estimates alone.

For a frozen policy family, however, numerical promises query the same audited risk and coverage quantities. One simultaneous support map therefore permits later selection among justified commitments without a target-count confidence correction. The results demonstrate what this flexibility costs: some populations require deferral, while others can be served under weaker supported promises or a different frozen policy. The relevant operational distinction is between the service level an operator prefers and the one the audit can substantiate. Even when service requirements are revised after auditing, supported numerical commitments can be selected without treating every prospective promise as a new statistical hypothesis. OAMT thereby preserves flexibility in advertised service tiers while distinguishing empirically attractive commitments from those substantiated by finite audit evidence.

\section*{Limitations}

\paragraph{Sampling and statistical scope.}
The 25 serving populations across three benchmark resources are not representative of all production workloads. The simultaneous guarantee applies separately to each serving population and requires a finite policy family fixed independently of an i.i.d. audit. Policy updates, shifts in serving distributions, or new model versions require renewed evidence; repeated split seeds are not independent population replications.

\paragraph{Measurements and service preferences.}
Benchmark-specific quality scores may reflect evaluator conventions, especially for judge-scored tasks. The numerical targets and ambition objective are controlled experimental choices rather than observed commercial contracts. Candidate-call expenditure is reconstructed using recorded token usage and benchmark tariffs; it excludes unmeasured serving costs, including retries and offline time-series caption generation.

\paragraph{Interpretation.}
The factorial interactions characterize complete policy--promise selection procedures, whose deployments and advertised targets may differ. Finer target choices consistently reduce empirical headroom, while changes in finite-test threshold crossings vary across settings. Such crossings do not directly establish population infeasibility. Statistically supported commitments may require less demanding promises, policy changes, or deferral.

\section*{Ethical Considerations}

Routing can reduce serving expenditure but may also send difficult or sensitive prompts to weaker systems \citep{kassem2026robust}. Population-average risk and coverage contracts do not establish safety or fairness for each subgroup, language, or harm category. Deployers should set consequence-sensitive loss definitions, verify important subpopulations, and preserve escalation paths for consequential requests. Certification indicates support for a specified statistical contract under sampling assumptions, not universal model safety or a guarantee of no errors. Benchmark outputs were reused without new provider calls; data users remain responsible for upstream licenses and governance requirements.

\bibliography{references}
\appendix

\section{Proof and Exact Bounds}
\label{app:proof}

\subsection{Exact one-sided bounds}

For $x$ successes in $n$ Bernoulli trials, write $B^{-1}(q;a,b)$ for the $q$-quantile of a Beta$(a,b)$ distribution. We use the exact one-sided Clopper--Pearson construction \citep{clopper1934use}. We set $\LC(\pi)=0$ when $M_{\pi}=0$; otherwise, with per-statement level $\delta$,
\begin{equation}
\LC(\pi)=B^{-1}(\delta;M_{\pi},n-M_{\pi}+1).
\end{equation}
Conditional on $M_{\pi}=m>0$, the accepted losses are Bernoulli draws from the accepted population. We set $\UR(\pi)=1$ when $M_{\pi}=0$ or $E_{\pi}=M_{\pi}$; otherwise,
\begin{equation}
\UR(\pi)=B^{-1}(1-\delta;E_{\pi}+1,M_{\pi}-E_{\pi}).
\end{equation}
Each one-sided Clopper--Pearson statement has coverage at least $1-\delta$. Conditioning on the realized accepted count and averaging preserves the risk statement unconditionally. Setting $\delta=\alpha/(2K)$ and applying a union bound establishes Eq.~\ref{eq:event}.

\subsection{Proof of Proposition~\ref{prop:map}}

Let $\mathcal E$ denote the event in Eq.~\ref{eq:event}. On $\mathcal E$, take any $(\pi,r,c)\in\cD_{\alpha}$. By definition of the map, $\UR(\pi)\le r$ and $\LC(\pi)\ge c$. By $\mathcal E$, $\risk(\pi)\le\UR(\pi)$ and $\cov(\pi)\ge\LC(\pi)$. Therefore
\begin{equation}
\risk(\pi)\le\UR(\pi)\le r,
\qquad
\cov(\pi)\ge\LC(\pi)\ge c.
\end{equation}
This statement holds for every member of $\cD_{\alpha}$ simultaneously. Hence it also holds for the output of any audit-dependent rule restricted to the map. Since $\Pr(\mathcal E)\ge1-\alpha$, the result follows. \hfill$\square$

Neither target count, target spacing, nor the choice utility enters this error allocation. Once $\mathcal E$ holds, target queries are deterministic comparisons with the same $2K$ bounds.

\subsection{Empirical frontier-contact lemma}
\begin{lemma}[Empirical frontier contact]
\label{lem:frontier}
For a fixed policy and continuous target path $t(z)=(r(z),c(z))$, suppose $r$ is continuous and nonincreasing, $c$ is continuous and nondecreasing, and the empirical feasible set is nonempty. If the most demanding empirically feasible point $z_{\mathrm{emp}}$ is interior, at least one constraint is active:
\begin{equation}
\widehat R(\pi)=r(z_{\mathrm{emp}})\quad\text{or}\quad
\widehat C(\pi)=c(z_{\mathrm{emp}}).
\end{equation}
For an ordered finite grid, if $z_j$ is the most demanding empirically feasible point and $z_{j+1}$ is infeasible, then at least one coordinate's remaining headroom is smaller than that coordinate's one-step target increment.
\end{lemma}

\paragraph{Proof.}

Fix a policy $\pi$ and write
\begin{equation}
\cF_{\mathrm{emp}}=\{z:\widehat R(\pi)\le r(z),\ \widehat C(\pi)\ge c(z)\}.
\end{equation}
Suppose $\cF_{\mathrm{emp}}$ is nonempty, $z_{\mathrm{emp}}=\max\cF_{\mathrm{emp}}$ lies in the interior of the target path, and both inequalities are strict at $z_{\mathrm{emp}}$. By continuity of $r$ and $c$, there is then a sufficiently small $\epsilon>0$ such that both inequalities remain satisfied at $z_{\mathrm{emp}}+\epsilon$. This contradicts maximality. Hence at least one empirical constraint is active.

For a finite ordered grid $z_1<\cdots<z_M$, let $z_j$ be the most demanding empirically feasible point with $j<M$. Since $z_{j+1}$ is infeasible, either $\widehat R(\pi)>r(z_{j+1})$ or $\widehat C(\pi)<c(z_{j+1})$. Feasibility at $z_j$ then gives, respectively,
\begin{equation}
h_R(\pi,t_j)<r(z_j)-r(z_{j+1})
\end{equation}
or
\begin{equation}
h_C(\pi,t_j)<c(z_{j+1})-c(z_j).
\end{equation}
Thus at least one coordinate's remaining headroom is bounded by the corresponding one-step target increment. Finer grids can therefore place a maximal empirical commitment closer to the same point-estimate frontier. \hfill$\square$

\section{Benchmark Construction and Measurement}
\label{app:data}
Table~\ref{tab:populations} identifies the evaluated serving populations and model pools.
\begin{table*}[t]
\centering\small
\begin{tabular}{p{.18\textwidth}p{.73\textwidth}}
\toprule
Benchmark & Frozen primary serving populations \\
\midrule
LLMRouterBench & AIME, ArenaHard, GPQA, HLE, LiveCodeBench, LiveMathBench, MMLU-Pro, SimpleQA, SWE-bench; 12,042 requests across ten eligible models. \\
SPROUT & GPQA (541), MATH (9,609), MMLU-Pro (11,786), MuSR (748), OpenHermes (19,323), RAGBench (1,662); 43,669 requests and twelve primary models (thirteen-model sensitivity separately). \\
xRouteBench & Time-series perception (560), ARC-Challenge (946), BoolQ (445), CommonsenseQA (450), GSM8K (950), HellaSwag (450), MBPP (835), MMLU (875), MMLU-Pro (427), OpenBookQA (942); 6,880 requests and eighteen candidate models. \\
\bottomrule
\end{tabular}
\caption{Evaluation populations and model pools. SPROUT family mixtures, rather than constituent task identifiers, are the units of certification and equal-family-weighted external reporting.}
\label{tab:populations}
\end{table*}

The LLMRouterBench retains ten eligible models: Claude Sonnet 4, DeepSeek R1 0528, DeepSeek V3 0324, DeepSeek V3.1 Terminus, Gemini 2.5 Flash, Gemini 2.5 Pro, GLM 4.6, GPT-5, Kimi K2 0905, and Qwen3-235B-A22B-2507. Model eligibility requires a complete outcome panel and a documented USD tariff \citep{li2026llmrouterbench}. Candidate model outputs are fully observed on the retained request panel, permitting counterfactual evaluation of each frozen router from cached responses. The release contains 291 unsuccessful calls with no recorded tokens; we retain their zero quality, zero binary success, and zero tariff-implied expenditure rather than dropping them. Tariff values are frozen to the documented OpenRouter snapshot.

SPROUT uses the CARROT release \citep{somerstep2025carrot}. We deduplicate normalized within-source prompts and exclude 274 cross-benchmark overlaps, retaining 43,669 requests with complete model outcomes. The primary pool includes twelve models: AWS Claude 3.5 Sonnet, AWS Titan Text Premier, GPT-4o, GPT-4o mini, Granite 3 2B/8B, Llama 3.1 8B, Llama 3.2 1B/3B, Llama 3.3 70B, Llama 3 405B, and Mixtral 8\,$\times\,$7B. The thirteen-model sensitivity adds Llama 3.1 70B, a candidate sharing the evaluator identity. Quality regressors fit the source fractional scores; cost regressors fit model-specific token counts valued under the published CARROT USD tariff. Binary ``success'' means full evaluator credit (score equal to one). Embeddings use the Sentence-Transformer model all-MiniLM-L12-v2 \citep{reimers2019sentencebert} and the family-only template \texttt{Dataset: \{family\}. Query: \{prompt\}}.

\section{Routing and Service-Target Details}
\label{app:routers}

\paragraph{Embedding KNN.}
The KNN quality and cost regressors use at most 32 fit-split neighbors with cosine distance and distance weighting. Quality targets are the source's original fractional quality. The cost regressor fits raw nonnegative USD expenditure and produces a distance-weighted arithmetic mean. The raw-cost target retains attempted calls recorded with zero tokens. Predicted routing loss is $(1-\mu)(1-\widehat q)+\mu\widehat J/s$ with a single fit-split cost normalization.

\paragraph{Embedding cluster.}
Cluster routing uses K-means with $\min(25,\lfloor\sqrt{n_{\mathrm{fit}}}\rfloor)$ clusters and ten initializations. Per-model quality and expenditure are within-cluster arithmetic means; the same routing loss is applied. The twelve cost weights are $\{0,.01,.025,.05,.1,.2,.35,.5,.7,.85,.95,1\}$. Four selection-only acceptance quantiles targeting $\{1,.8,.6,.4\}$ coverage give nominal $K=48$. Behaviorally equivalent policies remain in the prespecified confidence family; we do not reduce $K$ using audit outcomes.

\section{Numerical Service-Target Ladders}
\label{app:targets}
For the primary linear ladder, $z_i=(i-1)/11$ for $i\in\{1,\ldots,12\}$ and
\begin{align}
 r_i&=.75-.55z_i,&c_i&=.30+.55z_i,\\
 b_i&=.15+.85z_i.&&
\end{align}
The nonlinear sensitivity is $r_i=.75-.55z_i^{1.35}$, $c_i=.30+.55z_i^{.75}$, and $b_i=.15+.85\sqrt{z_i}$. The target-index subsets for the smaller menus are $\{6\}$ for $M=1$, $\{2,6,10\}$ for $M=3$, $\{1,2,4,6,8,10\}$ for $M=6$, and all twelve for $M=12$. The grids $M\in\{12,24,48,96\}$ uniformly subdivide the same continuous path $z\in[0,1]$. The continuous path uses $r(z)=.75-.55z$, $c(z)=.30+.55z$, and $b(z)=.15+.85z$. Each dense grid retains the permissive endpoint, although this does not imply that even this endpoint is certifiable in every serving population.

\section{Outcome Definitions and Aggregation}
\label{app:aggregation}
For a deployed $t=(r,c)$, the severity diagnostic sums the magnitudes of the two test-set boundary crossings,
\begin{equation}
 v_{\mathrm{test}}=[\widehat R_{\mathrm{test}}(\pi)-r]_+ + [c-\widehat C_{\mathrm{test}}(\pi)]_+.
\end{equation}
It is set to zero on deferral and is distinct from the binary failure indicator.

Let $D_i$ denote deployment and $F_i$ the held-out contract-failure indicator, defined as zero under deferral. With $N$ population--seed decision opportunities, report $N^{-1}\sum_iF_i$ as failure per opportunity and $N^{-1}\sum_iD_i$ as deployment. Conditional failure is $\sum_iF_i/\sum_iD_i$ when the denominator is positive. Conditional ambition is $\sum_i D_i b_i/\sum_iD_i$, while the descriptive opportunity-level ambition index is $N^{-1}\sum_iD_ib_i$ with deferred decisions assigned zero. The corresponding mean deployed cost is $\sum_iD_i J_i/\sum_iD_i$; cost per opportunity uses $N^{-1}\sum_iD_iJ_i$ and should not be mistaken for a real-world fallback-inclusive expense.

For benchmark-level inference, compute seed means within each dataset/family and then average those population means; for uncertainty use the $t_{G-1,.975}$ critical value and standard error across $G$ population means. For conditionally defined metrics, averaging the per-population deployed means and pooling all deployed opportunities need not agree. For example, at $M=12$ certified LLMRouterBench KNN conditional ambition equals .533 with equal weighting of the defined dataset-specific deployed means, versus .579 when pooling deployed observations; the analogous cluster values are .487 versus .576. For LLMRouterBench cluster, corresponding conditional expenditure also depends strongly on the aggregation rule. The two aggregation conventions weight populations differently when deployment rates vary. Appendix Table~\ref{tab:conditional-summary} compares those conditional averaging conventions. The main Table~\ref{tab:closure} instead reports an opportunity-level ambition index so that heterogeneous deployment cannot silently change its weighting. Table~\ref{tab:conditional-summary} separately reports both conditional averaging conventions. Primary failure and deployment comparisons retain equal-population weighting (equal seed counts make their pooled row means numerically identical). When a population never deploys, its conditional metric is undefined; it is excluded rather than assigned zero in an equal-population conditional mean.

\begin{table*}[t]
\centering\small
\begin{tabular}{lllrrr}
\toprule
Benchmark & Router & Choice & Pooled $b\mid D{=}1$ & Equal-pop. $b\mid D{=}1$ & $b$ / opportunity \\
\midrule
LLMRouterBench & KNN & Empirical & .739 & .733 & .731 \\
 & & Certified & .579 & .533 & .460 \\
LLMRouterBench & Cluster & Empirical & .726 & .720 & .718 \\
 & & Certified & .576 & .487 & .454 \\
SPROUT & KNN & Empirical & .817 & .817 & .817 \\
 & & Certified & .704 & .704 & .704 \\
SPROUT & Cluster & Empirical & .815 & .815 & .815 \\
 & & Certified & .699 & .699 & .699 \\
\bottomrule
\end{tabular}
\caption{Alternative summaries of constructed service ambition at twelve targets. ``Pooled'' weights each deployed decision equally; ``equal-pop.'' first averages within population and then averages the defined population means. The per-opportunity index sets deferrals to zero and is the primary ambition summary in Table~\ref{tab:closure}.}
\label{tab:conditional-summary}
\end{table*}

Table~\ref{tab:llmrouterbench-deploy-dataset} disaggregates certified deployment by LLMRouterBench dataset.
\begin{table}[t]
\centering\small
\begin{tabular}{lrr}
\toprule
LLMRouterBench dataset & KNN (\%) & Cluster (\%) \\
\midrule
AIME & 100 & 95 \\
ArenaHard & 100 & 100 \\
GPQA & 100 & 100 \\
HLE & 15 & 5 \\
LiveCodeBench & 100 & 100 \\
LiveMathBench & 100 & 100 \\
MMLU-Pro & 100 & 100 \\
SimpleQA & 100 & 100 \\
SWE-bench & 0 & 10 \\
\bottomrule
\end{tabular}
\caption{Certified LLMRouterBench deployment at twelve targets, with twenty seeds per dataset.}
\label{tab:llmrouterbench-deploy-dataset}
\end{table}

Table~\ref{tab:costs} reports tariff-derived expenditure with both deployment-conditional and per-opportunity denominators.
\begin{table*}[t]
\centering\small
\resizebox{\textwidth}{!}{%
\begin{tabular}{llrrrr}
\toprule
Benchmark & Router & Emp. USD / deploy & Cert. USD / deploy & Emp. USD / opportunity & Cert. USD / opportunity \\
\midrule
LLMRouterBench & KNN & .00591 & .00511 & .00585 & .00406 \\
LLMRouterBench & Cluster & .00801 & .00814 & .00792 & .00642 \\
SPROUT & KNN & .000633 & .000689 & .000633 & .000689 \\
SPROUT & Cluster & .000646 & .000682 & .000646 & .000682 \\
\bottomrule
\end{tabular}}
\caption{Frozen tariff-derived test expenditure at twelve targets. Per-deployment columns condition on deploying; per-opportunity columns set deferred attempts to zero. Tariff environments differ by benchmark.}
\label{tab:costs}
\end{table*}

\begin{figure*}[t]
 \centering
 \includegraphics[width=.92\textwidth]{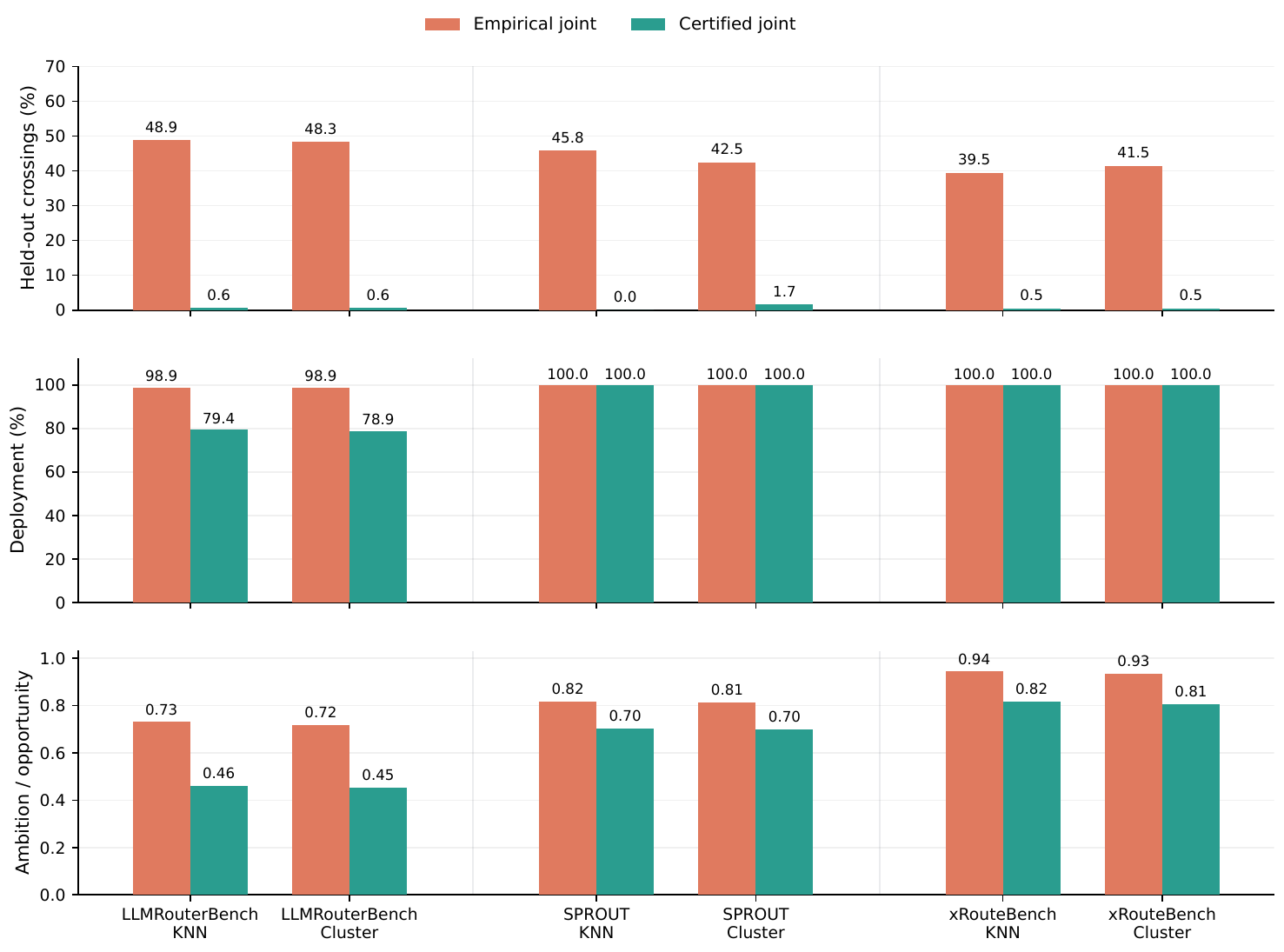}
 \caption{Observed held-out threshold crossings, deployment, and constructed per-opportunity service ambition at twelve targets across all three benchmark resources and both primary routers. Benchmarks are not pooled; metrics are equal-population means within each resource. Deferrals count as no crossing and zero ambition. Conditional ambition and LLMRouterBench dataset-level deployment appear in Tables~\ref{tab:conditional-summary} and~\ref{tab:llmrouterbench-deploy-dataset}.}
 \label{fig:tradeoff}
\end{figure*}

Figure~\ref{fig:tradeoff} visualizes the primary reliability, deployment, and ambition tradeoff.

\section{Factorial Workflows and Sensitivity}
\label{app:factorial-details}
Table~\ref{tab:factorial-cells} reports the four workflow failure rates underlying the main interaction contrasts.
\begin{table*}[t]
\centering\small
\begin{tabular}{llrrrr}
\toprule
Benchmark & Router & Fixed/fixed & Adaptive/fixed & Fixed/adaptive & Adaptive/adaptive \\
\midrule
LLMRouterBench & KNN & 50.0 & 40.0 & 27.8 & 48.9 \\
LLMRouterBench & Cluster & 48.9 & 34.4 & 32.2 & 48.3 \\
SPROUT & KNN & 53.3 & 33.3 & 25.0 & 45.8 \\
SPROUT & Cluster & 35.0 & 30.8 & 21.7 & 42.5 \\
\bottomrule
\end{tabular}
\caption{Four factorial workflow failure rates in percentage points of decision opportunities at twelve primary targets. The corresponding deployment rates are shown in Figure~\ref{fig:factorial}.}
\label{tab:factorial-cells}
\end{table*}

A supplemental post hoc comparison conditions on opportunities where all four procedures deploy; observed failure interactions remain positive at +19.9, +17.8, +32.7, and +13.2 percentage points for LLMRouterBench KNN/cluster and SPROUT KNN/cluster. These attenuated contrasts cannot eliminate deployment-related confounding: the common subset is selected by the workflows' decisions. They are supplementary diagnostics, not replacements for the prespecified interaction estimand.

\section{Dense-Target Numerical Outcomes}
\label{app:dense}
Table~\ref{tab:dense-endpoints} quantifies changes in headroom and empirical failure; Table~\ref{tab:continuous-closure} reports the corresponding continuous-target empirical and certified outcomes. Table~\ref{tab:cert-ambition-refinement} compares certified ambition and deployment at the two menu resolutions.
\begin{table*}[t]
\centering\small
\resizebox{\textwidth}{!}{%
\begin{tabular}{llrrrr}
\toprule
Benchmark & Router & Emp. headroom $M=12$ & Emp. headroom cont. & Failure $M=12$ (\%) & Failure cont. (\%) \\
\midrule
LLMRouterBench & KNN & .0180 & .0092 & 48.9 & 59.4 \\
LLMRouterBench & Cluster & .0179 & .0071 & 48.3 & 61.7 \\
SPROUT & KNN & .0158 & .0070 & 45.8 & 64.2 \\
SPROUT & Cluster & .0211 & .0101 & 42.5 & 55.0 \\
\bottomrule
\end{tabular}}
\caption{Empirical endpoint comparison as numerical targets are refined from twelve choices to continuous selection. Values are point-estimate headroom and held-out failure per population--seed opportunity. Intermediate values appear in Figure~\ref{fig:resolution}.}
\label{tab:dense-endpoints}
\end{table*}

\begin{table*}[t]
\centering\small
\begin{tabular}{llrrrr}
\toprule
Benchmark & Router & Emp. fail cont. & Cert. fail cont. & Cert. deploy cont. & Cert. ambition cont. \\
\midrule
LLMRouterBench & KNN & 59.4\% & 1.7\% & 79.4\% & .606 \\
LLMRouterBench & Cluster & 61.7\% & 1.7\% & 78.9\% & .601 \\
SPROUT & KNN & 64.2\% & 4.2\% & 100\% & .724 \\
SPROUT & Cluster & 55.0\% & 2.5\% & 100\% & .725 \\
\bottomrule
\end{tabular}
\caption{Continuous-target empirical-versus-certified reliability and certified deployment. Certified ambition is conditional on deployment and pooled across deployed decisions.}
\label{tab:continuous-closure}
\end{table*}

\begin{table*}[t]
\centering\small
\begin{tabular}{llrrr}
\toprule
Benchmark & Router & Ambition $M=12$ & Ambition continuous & Deployment (both) \\
\midrule
LLMRouterBench & KNN & .460 & .482 & 79.4\% \\
LLMRouterBench & Cluster & .454 & .474 & 78.9\% \\
SPROUT & KNN & .704 & .724 & 100\% \\
SPROUT & Cluster & .699 & .725 & 100\% \\
xRouteBench & KNN & .817 & .840 & 100\% \\
xRouteBench & Cluster & .806 & .829 & 100\% \\
\bottomrule
\end{tabular}
\caption{Constructed certified service-ambition index per decision opportunity under twelve versus continuously selectable numerical targets, with deferrals assigned zero ambition. Within each resource, serving populations are equally weighted. The same frozen $K=48$ policy-level confidence allocation is used at both resolutions; this table reports descriptive ambition, not the guarantee itself.}
\label{tab:cert-ambition-refinement}
\end{table*}

\section{Certified Policy and Promise Changes}
\label{app:decisions}
Table~\ref{tab:changes} decomposes policy identity and changes in promised service levels among certified-deployed opportunities.
\begin{table*}[t]
\centering\small
\resizebox{\textwidth}{!}{%
\begin{tabular}{llrrrr}
\toprule
Benchmark & Router & Same policy (\%) & Weaker promise (\%) & Same policy and weaker (\%) & Certified deploy (\%) \\
\midrule
LLMRouterBench & KNN & 53.1 & 93.0 & 51.7 & 79.4 \\
LLMRouterBench & Cluster & 49.3 & 88.0 & 48.6 & 78.9 \\
SPROUT & KNN & 41.7 & 64.2 & 19.2 & 100.0 \\
SPROUT & Cluster & 44.2 & 62.5 & 26.7 & 100.0 \\
\bottomrule
\end{tabular}}
\caption{Exploratory decomposition of empirical versus certified decisions at $M=12$, conditional on certified deployment. Policy identity uses exact policy-ID equality; categories overlap and are not mutually exclusive.}
\label{tab:changes}
\end{table*}

On certified-deployed LLMRouterBench KNN opportunities, empirical versus certified maximum accepted-error promise averages 28.7\% versus 47.2\%, and minimum coverage promise averages 76.3\% versus 57.8\%. SPROUT KNN averages 31.8\% versus 39.1\% and 73.2\% versus 65.9\%, respectively. Comparing empirical decisions only within the certified-deployed subset avoids attributing the paired target change to a change in which opportunities enter the average.

\section{SPROUT Heterogeneity and Prespecified Sensitivities}
\label{app:sensitivity}
We report the six SPROUT family populations separately; their constituent task identifiers are not treated as independent certification units. Primary failure interactions are positive on five of six families for KNN and cluster; MATH contributes a zero interaction under both. Prespecified leave-one-family-out means remain positive. The thirteen-model sensitivity retains positive interaction estimates and low observed certified failure. The nonlinear target ladder preserves positive interaction point estimates across all four primary settings; the SPROUT KNN interval includes zero. These checks vary model eligibility or the target-value curve; they are not independent confirmation panels. Table~\ref{tab:robustness} summarizes severity and nonlinear-target interactions; Table~\ref{tab:sprout-families} reports each SPROUT family.

\begin{table*}[!htbp]
\centering\small
\begin{tabular}{llrr}
\toprule
Benchmark & Router & Severity interaction [95\% CI] & Nonlinear failure interaction [95\% CI], pp \\
\midrule
LLMRouterBench & KNN & .0188 [.0074,.0301] & +35.6 [21.9,49.2] \\
LLMRouterBench & Cluster & .0268 [.0068,.0468] & +29.4 [19.8,39.1] \\
SPROUT & KNN & .0154 [.0005,.0303] & +23.3 [-2.7,49.4] \\
SPROUT & Cluster & .0134 [-.0099,.0368] & +26.7 [0.2,53.1] \\
\bottomrule
\end{tabular}
\caption{Primary $M=12$ violation-severity interactions and alternative nonlinear target-ladder failure sensitivity. Intervals summarize variation across datasets or families.}
\label{tab:robustness}
\end{table*}

\begin{table*}[!t]
\centering\small
\begin{tabular}{lrrrr}
\toprule
 & \multicolumn{2}{c}{Interaction (pp)} & \multicolumn{2}{c}{Cert. fail (\%)} \\
Family & KNN & Cluster & KNN & Cluster \\
\midrule
GPQA & +50 & +50 & 0 & 10 \\
MATH & 0 & 0 & 0 & 0 \\
MMLU-Pro & +35 & +20 & 0 & 0 \\
MuSR & +45 & +45 & 0 & 0 \\
OpenHermes & +70 & +25 & 0 & 0 \\
RAGBench & +45 & +10 & 0 & 0 \\
\bottomrule
\end{tabular}
\caption{SPROUT family-level factorial interactions and certified failure at twelve targets, averaged over twenty seeds per family.}
\label{tab:sprout-families}
\end{table*}

\section{xRouteBench Protocol and Population-Level Results}
\label{app:xroute}

\paragraph{Serving-population eligibility.}
The xRouteBench evaluation uses serving populations with at least 400 retained nonoverlapping requests. MATH contains 279 such requests and is excluded under this eligibility criterion. The final ten-population panel contains 6,880 requests, 18 candidate models, and 123,840 request--model outcome records. The eligibility rules and panel were fixed before computing the xRouteBench study outcomes. Table~\ref{tab:xroute-pops} reports all ten populations, including zero interactions.

\begin{table*}[t]
\centering\small
\resizebox{\textwidth}{!}{%
\begin{tabular}{lrrrrr}
\toprule
Population & Requests & KNN $\Delta$ (pp) & Cluster $\Delta$ (pp) & KNN cert. fail. (\%) & Cluster cert. fail. (\%) \\
\midrule
Time-series perception & 560 & +65.0 & +35.0 & 0.0 & 5.0 \\
ARC-Challenge & 946 & +0.0 & +10.0 & 0.0 & 0.0 \\
BoolQ & 445 & +0.0 & +5.0 & 0.0 & 0.0 \\
CommonsenseQA & 450 & +50.0 & +40.0 & 0.0 & 0.0 \\
GSM8K & 950 & +20.0 & +15.0 & 0.0 & 0.0 \\
HellaSwag & 450 & +15.0 & +30.0 & 0.0 & 0.0 \\
MBPP & 835 & +40.0 & +40.0 & 0.0 & 0.0 \\
MMLU & 875 & +20.0 & +35.0 & 5.0 & 0.0 \\
MMLU-Pro & 427 & +70.0 & +55.0 & 0.0 & 0.0 \\
OpenBookQA & 942 & +0.0 & +0.0 & 0.0 & 0.0 \\
\midrule
\textbf{Panel mean (equal-pop.)} & \textbf{6,880} & \textbf{+28.0} & \textbf{+26.5} & \textbf{0.5} & \textbf{0.5} \\
\bottomrule
\end{tabular}
}
\caption{xRouteBench: complete ten-population panel. Interactions and certified failure are at $M=12$ and are averages over twenty splits within each population; the panel mean gives equal weight to populations, not requests. The reported 95\% interaction intervals are [8.9, 47.1] pp for KNN and [13.7, 39.3] pp for cluster.}
\label{tab:xroute-pops}
\end{table*}

\paragraph{Serving inputs and economic scope.}
For the nine generic-language populations, routing uses the frozen xRouteBench query representation; the time-series perception population contains 560 retained requests, one per conservatively distinct upstream time-series source group. Its released routing text includes raw numerical series values and a caption generated by the benchmark's offline fixed Gemma-3-27B-IT captioner prior to model selection. It contains no candidate output, correctness label, or held-out answer. Both KNN and cluster use the same released text embeddings, without reproducing caption generation. Candidate-call expenditure equals recorded token counts multiplied by benchmark-specific USD token tariffs; it is an estimated within-panel proxy, not verified invoices. The caption-generation expenditure is unavailable and omitted. No end-to-end cost comparison is implied by the tiny observed tariff differences.

\paragraph{Shared experimental protocol.}
For each population and twenty seeds, source-disjoint requests follow the same 40/20/20/20 fitting/selection/audit/test design, frozen $K=48$ KNN/cluster policy menus, $\alpha/(2K)$ exact one-sided confidence allocation, twelve-target ladder and dense/continuous numerical choices, and empirical-versus-supported selection rule used for LLMRouterBench and SPROUT. The confidence event is defined within each independently audited serving population, not simultaneously across all ten populations. Student-$t$ intervals are descriptive across ten equal-weight population means after averaging seeds.

\paragraph{Factorial and certified outcomes.}
At $M=12$, the four workflow failure rates $(FF,AF,FA,AA)$ are $(38.5,32.0,18.0,39.5)\%$ for KNN and $(40.0,33.0,22.0,41.5)\%$ for cluster. These show the conditional reversal for xRouteBench itself, in addition to the aggregate difference-in-differences. The observed policy--target failure interactions are +28.0 percentage points for KNN and +26.5 for cluster, with positive values on seven and nine populations, respectively, and zero on the remainder. When the policy is independent of the audit, target adaptation reduces observed failure by 20.5 points (KNN) and 18.0 points (cluster); with audit-selected policies it raises failure by 7.5 and 8.5 points, respectively. Table~\ref{tab:xroute-tradeoff} gives the complete joint-commitment reliability, deployment, ambition, and USD expenditure tradeoffs. The time-series population contributes interactions of +65 and +35 points for KNN and cluster, with empirical-to-certified observed failure of 70\% to 0\% and 75\% to 5\%, respectively, and 100\% deployment. This is one time-series perception serving population.

\begin{table*}[t]
\centering\small
\begin{tabular}{llrrrrrr}
\toprule
 & & \multicolumn{2}{c}{Failure (\%)} & \multicolumn{2}{c}{Service ambition / opportunity} & \multicolumn{2}{c}{Call cost / opportunity (USD)} \\
Router & Rule & Emp. & Cert. & Emp. & Cert. & Emp. & Cert. \\
\midrule
KNN & Joint commitment & 39.5 & 0.5 & .944 & .817 & $0.000035$ & $0.000060$ \\
Cluster & Joint commitment & 41.5 & 0.5 & .934 & .806 & $0.000042$ & $0.000069$ \\
\bottomrule
\end{tabular}
\caption{xRouteBench $M=12$ empirical versus certified selection, equal-population mean after seed averaging. All empirical and certified joint procedures deploy in 100\% of opportunities. Confidence support is achieved with less ambitious promises and, on average, higher candidate-call expenditure. Costs exclude unobserved time-series caption generation and are not full-system service costs.}
\label{tab:xroute-tradeoff}
\end{table*}

\paragraph{Dense numerical targets.}
Table~\ref{tab:xroute-dense} reports the controlled target-resolution result. Reducing empirical point-estimate headroom is consistently observed at the continuous endpoint. The related increase in held-out failure is clearly positive for KNN but less precise for cluster, with an interval crossing zero. The endpoint patterns distinguish consistent empirical-headroom erosion from heterogeneous finite-test threshold crossings. Under continuous target choice, empirical crossings reach 47.0\%/44.0\% (KNN/cluster), versus 2.0\%/1.5\% under certification, with 100\% certified deployment for both routers.

\begin{table*}[t]
\centering\small
\begin{tabular}{lrrrrrr}
\toprule
Router & $h_{12}$ & $h_{\mathrm{cont}}$ & $\Delta h$ [95\% CI] & Fail. $M{=}12$ & Fail. cont. & $\Delta$ fail. [95\% CI] \\
\midrule
KNN & 0.04197 & 0.03747 & $-.00450$ $[-.00822,-.00079]$ & 39.5\% & 47.0\% & $+7.5$ $[3.3,11.7]$ \\
Cluster & 0.03287 & 0.02646 & $-.00642$ $[-.01139,-.00145]$ & 41.5\% & 44.0\% & $+2.5$ $[-1.7,6.7]$ \\
\bottomrule
\end{tabular}
\caption{xRouteBench dense-target empirical endpoints. Each contrast compares the same frozen prediction and split panels at twelve numerical targets versus continuous choice; uncertainty is described across ten populations.}
\label{tab:xroute-dense}
\end{table*}

\section{Pairwise-Preference Router Robustness (TextMF)}
\label{app:textmf}

We evaluate a matrix-factorization preference router implemented from the architecture of \citet{ong2024routellm}. It uses GPT-5 and Gemini~2.5~Flash on the same nine LLMRouterBench datasets and twenty split seeds as the primary study. A 64-dimensional preference model is fitted on the 40\% fitting split using non-tied pairwise outcomes (30 epochs); the selection, audit, and test splits remain separate. Unlike the twelve cost weights used by KNN/cluster, its frozen nominal $K=48$ menu crosses twelve strong-model allocation rates with four acceptance settings. Exact risk/coverage bounds use the same $\alpha/(2K)$ allocation and support the same numerical target paths. Its distinct candidate models and policy construction provide an architectural robustness comparison.

Table~\ref{tab:textmf-factorial} reports the four selection workflows at twelve targets. The failure interaction is +32.2 percentage points (95\% dataset-level $t$ interval [20.7, 43.8]).

\begin{table}[H]
\centering\small
\begin{tabular}{lrr}
\toprule
Policy / target choice & Failure (\%) & Deploy (\%) \\
\midrule
Fixed / fixed & 43.9 & 90.0 \\
Adaptive / fixed & 32.8 & 74.4 \\
Fixed / adaptive & 22.8 & 82.8 \\
Adaptive / adaptive & 43.9 & 91.7 \\
\bottomrule
\end{tabular}
\caption{TextMF factorial workflow outcomes at twelve service targets. Failure and deployment are per decision opportunity, averaged over nine datasets and twenty split seeds.}
\label{tab:textmf-factorial}
\end{table}

With the fixed policy, target adaptation lowers failure by 21.1 percentage points; under audit-adaptive policy selection, it raises failure by 11.1 points. At $M=12$, certification lowers mean violation severity from .02925 to .00005, while the constructed ambition index per opportunity falls from .690 to .471. Conditional-on-deployment ambition depends on whether deployments are pooled or population means are equally weighted (Appendix~\ref{app:aggregation}). The low deployment on HLE (5\%) and absence on SWE-bench are not counted as zero-valued conditional observations.

Under continuous target selection, empirical held-out failure is 50.6\%, versus 0.6\% for certified selection at the same 78.3\% certified deployment. At 24, 48, and 96 discrete targets, certified failure is 1.1\% for each, without a target-count confidence correction. The qualitative interaction and certification tradeoff therefore extend to a learned pairwise-preference architecture.

\section{Supplementary Reproduction Materials}
\label{app:reproduction}
The accompanying supplementary archive provides reproduction materials for the experiments reported in this paper, including implementations, experimental configurations, data specifications, and machine-readable results. Instructions for regenerating the reported tables and figures are included in the archive.

\end{document}